\documentclass[letterpaper]{article} 
\usepackage{aaai2027}  
\usepackage[hyphens]{url}  
\usepackage{graphicx} 
\usepackage{natbib}  
\usepackage{caption} 
\usepackage{algorithm}
\usepackage{algorithmic}
\usepackage[hyphens]{url}
\usepackage{graphicx}
\usepackage{natbib}
\usepackage{caption}
\usepackage{amsmath,amsfonts,amssymb}
\usepackage{booktabs}
\usepackage{colortbl}
\definecolor{methodpurple}{RGB}{244,238,250}
\usepackage{multirow}
\usepackage{array}
\usepackage{tabularx}
\usepackage{xspace}
\usepackage{listings}
\usepackage[most]{tcolorbox}
\newtcblisting{promptbox}[1][Prompt]{
  listing only,
  breakable,
  enhanced,
  title={#1},
  colback=black!2,
  colframe=black!35,
  coltitle=black,
  fonttitle=\bfseries\small,
  boxrule=0.4pt,
  arc=1pt,
  left=5pt,
  right=5pt,
  top=4pt,
  bottom=4pt,
  before skip=6pt,
  after skip=6pt,
  listing options={
    basicstyle=\ttfamily\small,
    breaklines=true,
    columns=fullflexible,
    keepspaces=true,
    showstringspaces=false
  }
}

\usepackage{newfloat}
\usepackage{listings}
\DeclareCaptionStyle{ruled}{labelfont=normalfont,labelsep=colon,strut=off} 
\floatstyle{ruled}
\newfloat{listing}{tb}{lst}{}
\floatname{listing}{Listing}

\usepackage{booktabs}

\title{EpisodicBench: Do Multimodal Embedding \\ Models Really Understand Videos?}

\author{
    Yu Huang\textsuperscript{\rm 1,2},
    Yibo Yan\textsuperscript{\rm 1,2,3},
    Jiejian Zhang\textsuperscript{\rm 2},
    Jiahao Huo\textsuperscript{\rm 1},
    Yi Cao\textsuperscript{\rm 2},
    Mingdong Ou\textsuperscript{\rm 2}\setcounter{footnote}{2}\thanks{Project Lead: mingdong.omd@alibaba-inc.com}\setcounter{footnote}{1},\\
    Jungang Li\textsuperscript{\rm 1},
    Hanqian Li\textsuperscript{\rm 1},
    Yonghua Hei\textsuperscript{\rm 1,3},
    Haowen Xiang\textsuperscript{\rm 1},
    Xuming Hu\textsuperscript{\rm 1,3}\thanks{Corresponding Author: xuminghu@hkust-gz.edu.cn}
}
\affiliations{
    \textsuperscript{\rm 1}The Hong Kong University of Science and Technology (Guangzhou)\\
    \textsuperscript{\rm 2}Alibaba Cloud Computing\\
    \textsuperscript{\rm 3}The Hong Kong University of Science and Technology
}

\begin{document}

\maketitle

\begin{abstract}

Existing video retrieval benchmarks primarily evaluate whether models can match textual descriptions with visual content. However, in real-world, people rarely search for videos by recalling literal descriptions. Instead, they retrieve videos by remembering meaningful and abstractive episodes. Since multimodal embedding models has become the dominant component in modern retrieval system, the discrepancy raises a fundamental question: \textit{Do they truly understand videos like human beings?} To answer this question, we introduce \textbf{EpisodicBench}, the \textit{first} benchmark to systematically evaluate the capability of MLLM-based embedding models to represent complex video semantics under the \textbf{Partially Relevant Video Retrieval} (PRVR) setting. EpisodicBench contains diverse untrimmed videos spanning multiple domains and pairs them with episodic queries derived from temporally grounded dense captions. Unlike conventional description level queries, episodic queries evaluate whether the embedded representation can capture implicit intentions, causal relations, and high level semantics beyond explicit visual observations. Experimental results demonstrate that current state-of-the-art multimodal embedding models still struggle to retrieve videos from such episodic queries, since \textbf{none of them achieves an R@1 above 50\%}. Further analyses examine the impact of the audio modality and different query characteristics and video properties, revealing key challenges for video retrieval beyond description matching.

\end{abstract}

\begin{links}
    \link{Code}{https://github.com/hardenyu21/EpisodicBench}
    \link{Datasets}{https://huggingface.co/datasets/Vectora/EpisodicBench}
\end{links}

\section{Introduction}

Recent advances in Multimodal Large Language Models (MLLMs) have significantly advanced their capability of understanding complex videos~\citep{bai2025qwen3, zhang2025videollama, an2026llava}. Beyond simple visual perception, they have demonstrated promising capabilities in temporal understanding~\citep{xun2026rtv}, video reasoning~\citep{fu2026video} and moment localization~\citep{yuan2026momentseeker}. Meanwhile, multimodal embedding models built upon these advances have become widely adopted in modern information retrieval systems~\citep{jiang2024vlm2vec, meng2025vlm2vec, guo2025towards, li2026qwen3}. However, despite these achievements, it remains unclear whether current Text-to-Video Retrieval (T2VR) benchmarks can adequately evaluate their ability to capture the semantics of complex video content, instead of simply perceiving the shallow visual content. 

\begin{figure}[t]
\centering
\includegraphics[width=0.95\columnwidth]{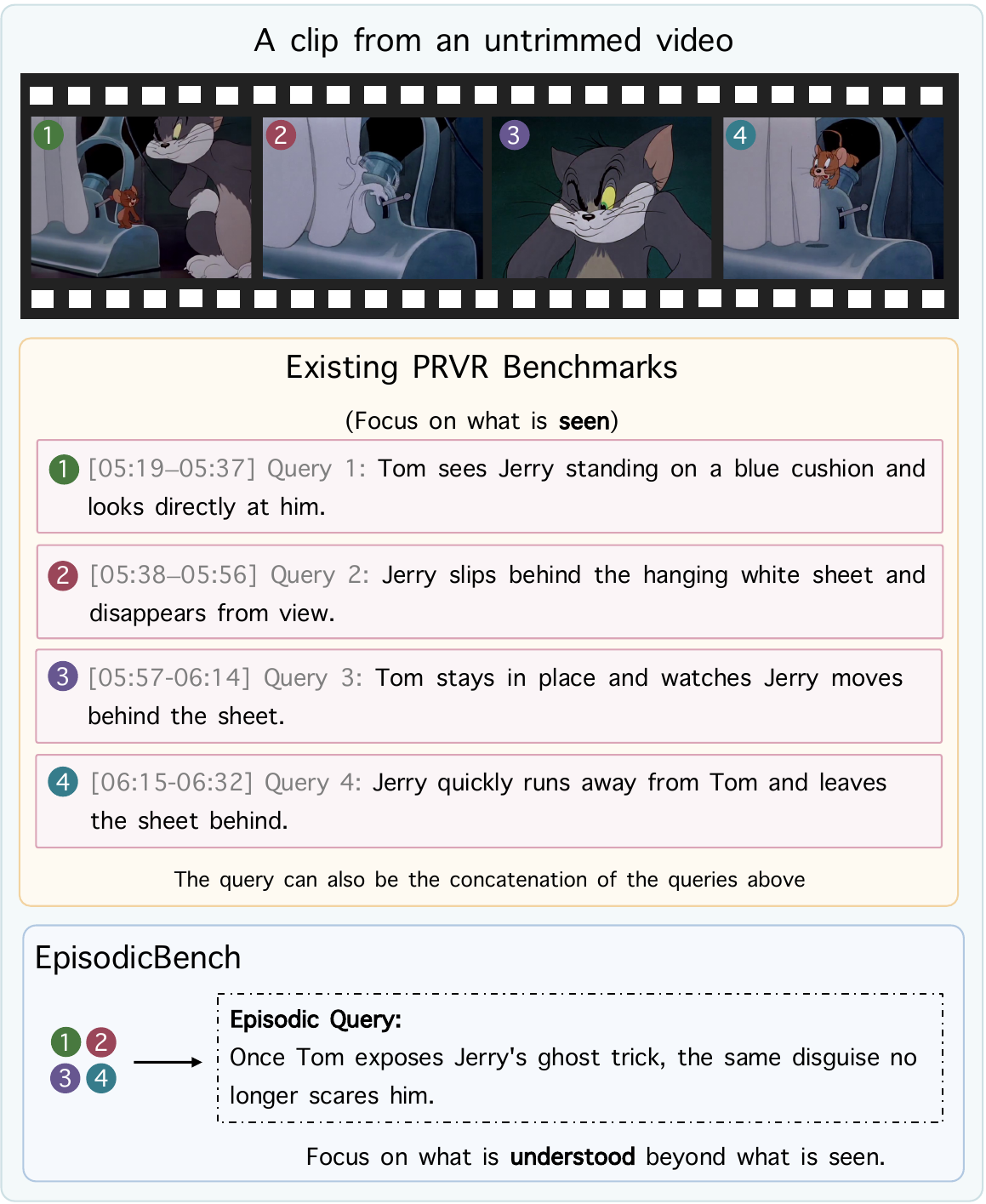} 
\caption{Comparison of the setting between EpisodicBench and existing PRVR benchmarks.}
\label{fig1}
\end{figure}

Previous works such as MSR-VTT~\citep{xu2016msr} and VATEX~\citep{Wang_2019_ICCV} mainly focus on the perfect alignment of a trimmed video with the given query or description. Instead, in real-world applications, videos are always untrimmed and contains only partially relevant content to the query. To bridge this gap, Partially Relevant Video Retrieval (PRVR)~\citep{dong2022partially} is introduced, which extends video retrieval beyond trimmed clips by considering videos that contain query-relevant segments, subsequent works~\citep{li2026revisiting, li2026imagine, li2025enhancing, moon2026mitigating} have further improved retrieval performance under this setting. However, existing PRVR benchmarks largely inherit query formulations from video captioning and temporal grounding datasets~\citep{krishna2017dense, gao2017tall, lei2020tvr, lei2021detecting}, as shown in Figure~\ref{fig1}, where the main evaluated capability of the models is still the shallow visual perception instead of high-level semantics extraction. Thus, a question for the current advanced multimodal embedding models is: \textit{Do they really understand the complicated videos?}

To answer this question, we introduce \textbf{EpisodicBench}, the first benchmark to systematically evaluate the capability of MLLM-based embedding models to capture complex video semantics under the PRVR setting. EpisodicBench evaluates embedding models from four perspectives: Semantic Reasoning, Temporal Understanding, Discourse Understanding, and Structured Understanding, covering twelve fine-grained capabilities. It contains 4K videos from diverse domains and over 17K queries, where each query requires embedding models to capture high-level semantic information beyond literal visual descriptions. The design philosophy behind these queries is inspired by human video recollection: \textit{when I recall a video, what aspects of the episode do I actually remember?} This perspective motivates us to move beyond literal visual descriptions and construct queries that capture the semantic identity of a video episode, as shown in Figure~\ref{fig1}.

We further evaluate a wide range of multimodal embedding models and find that none of them achieves an R@1 above 50\%, highlighting the challenges of episodic video retrieval. Further analysis reveals that while current MLLM-based embedding models can effectively align textual queries with observable video content, they still struggle to capture the deeper semantic structures required for complex video retrieval. We also investigate the role of audio modality and find that incorporating audio information consistently improves retrieval performance across omni-modal embedding models, demonstrating the potential of unified multimodal representations to leverage complementary auditory and visual cues for episode-level video retrieval. Overall, our contribution are summarized as follows:


    


\begin{itemize}

    \item We introduce \textbf{EpisodicBench}, the first benchmark to systematically evaluate the capability of MLLM-based embedding models to represent complex video semantics under the PRVR setting. 

    \item We introduce a hierarchical query taxonomy with four semantic perspectives and twelve fine-grained capabilities, providing a systematic framework for analyzing the strengths and limitations of multimodal embedding models in episodic video retrieval.

    \item We conduct extensive evaluations on a wide range of embedding models, including MLLM-based and OmniLLM-based embedding models. The results demonstrate current models still struggle to capture the deeper semantic structures required for episodic video retrieval.

\end{itemize}

\section{Related Work}

\paragraph{Text-to-Video Retrieval.}

T2VR has been extensively studied in the field of information retrieval. 
Early benchmarks, including MSR-VTT~\citep{xu2016msr} and VATEX~\citep{Wang_2019_ICCV}, establish large-scale video-text datasets for evaluating the alignment between textual descriptions and visual content. 
Early approaches mainly focus on learning effective joint representations between videos and texts through contrastive learning, including CLIP-based methods and video-specific representation learning~\citep{luo2021clip4clip, Bain2021ICCV}. 
Besides, temporal grounding and video corpus moment retrieval methods~\citep{lei2020tvr, gao2017tall, lei2021detecting} extend retrieval by jointly considering video-level relevance and temporal localization. 
PRVR~\citep{dong2022partially} further formulates the scenario where a video is considered relevant as long as it contains a query-related segment, while the retrieval target remains the complete video. 
Following this setting, recent works investigate improved temporal modeling, semantic aggregation, and weakly supervised learning strategies for PRVR~\citep{li2025enhancing,song2025towards,moon2025prototypes}. 
Although effective, their evaluation protocols are built upon captioning and temporal grounding datasets. 
Consequently, queries are typically constructed as localized descriptions of visible video content. 
Such query formulations are effective for measuring fine-grained text-video alignment, but provide limited evaluation of whether retrieval models capture the broader semantic structure of video content beyond directly observable descriptions. 
Thus, EpisodicBench complements existing retrieval benchmarks by focusing on episode-level semantic retrieval in the PRVR setting.
\begin{figure*}[t]
\centering
\includegraphics[width=0.95\textwidth]{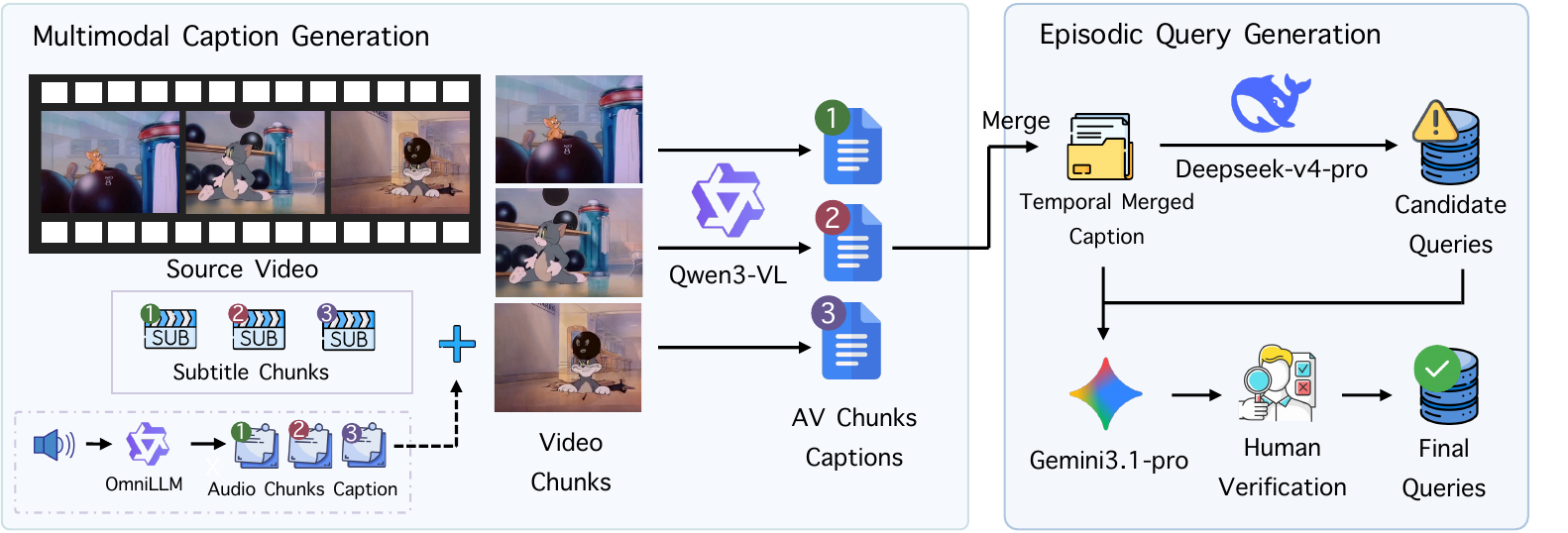} 
\caption{Construction pipeline of EpisodicBench. The pipeline is a two-stage framework with human verification. When conduct multimodal caption generation, the audio track is only captioned and used when subtitle is not available.}
\label{fig2: pip}
\end{figure*}

\paragraph{MLLMs for Retrieval.}

Recent advances in MLLMs have introduced new opportunities for building more powerful retrieval systems~\citep{wang2025cross,yan2026unlocking}. 
Unlike conventional vision-language models that mainly learn shallow correspondence between visual and textual signals, MLLMs demonstrate stronger capabilities in visual perception, temporal reasoning, and semantic interpretation through large-scale multimodal instruction tuning~\citep{bai2025qwen3}. 
Several recent works investigate how to adapt MLLMs into general-purpose embedding models. 
VLM2Vec~\citep{jiang2024vlm2vec} explores converting vision-language models into instruction-aware embedding models and demonstrates strong generalization across diverse multimodal tasks. 
MM-Embed~\citep{lin2025mm} further studies universal multimodal bi-encoders and reveals that strong multimodal understanding capability does not always translate into effective embedding spaces due to modality bias and representation alignment issues. 
Subsequent works, such as VLM2Vec-V2 and other multimodal embedding frameworks~\citep{meng2025vlm2vec,huang2026mmeb}, extend evaluation toward broader modalities and more complex retrieval scenarios. 
For video retrieval, recent approaches further incorporate temporal modeling and video-specific representations into MLLM-based embedding models. 
Recent video embedding frameworks~\citep{guo2025towards,gupta2026vill} investigate how MLLMs can produce scalable video representations. 
Meanwhile, omni-modal embedding models extend this paradigm by jointly considering additional modalities such as audio, enabling unified retrieval across text, image, video, and audio inputs~\citep{xu2025omni,tang2025wave}. 
However, existing evaluations still mainly focus on description-level matching. 
Whether these representations preserve episode-level semantics required for complex video retrieval remains insufficiently explored, which motivates our EpisodicBench.

\section{EpisodicBench}

\label{sec: bench}

In this section, we introduce the source of our video corpus and then illustrate how we construct our EpisodicBench. Finally, we make an introduction of our query taxonomy and a comparison to the existing T2VR benchmarks.

\subsection{Video Corpus Collection}

We mainly collect video corpus from the open-sourced VideoQA Benchmarks and Moment Localization Benchmarks, since these VQA Benchmarks contain untrimmed videos from a diverse domains, such as short films, life records, sports videos, televisions, cartoons, and educational videos. We mainly collect from VideoMME~\citep{fu2025video}, VideoMME-V2~\citep{fu2026video}, Video-Holmes~\citep{cheng2025video}, VideoMathQA~\citep{rasheed2025videomathqa}, MomentSeeker~\citep{yuan2026momentseeker}, QVHighlights~\citep{lei2021detecting}.

\subsection{Data Construction Pipeline}

\label{sec: data_pipeline}

\paragraph{Multimodal Caption Generation.}
As illustrated in Fig.~\ref{fig2: pip}, we construct EpisodicBench through a two-stage pipeline consisting of multimodal caption generation and episodic query construction. Given an untrimmed video, We firstly divide the video into several chunks. When the subtitle of the video is available, we align the subtitle chunks with the corresponding video segments and fed them to a VLLM to generate chunks caption. In our pipeline, we use Qwen3-VL-235B-A22B-Instruct~\cite{bai2025qwen3} for multimodal caption generation. For those videos whose subtitles are not available, we extract the audio track and generate audio-derived captions using Qwen3.5-Omni~\cite{team2026qwen3}, which are then used as an alternative textual source. The generated captions from all chunks are subsequently merged according to their timestamps to form a temporally structured description of the entire video. This design enables the captioning process to preserve both visual information and complementary linguistic or auditory context. Moreover, we divide those videos with an extremely long duration (e.g., more than 30 minutes) into several isolated video clips, and each video clip is regarded as an independent video in the video corpus; Meanwhile, we concatenate a set of videos with an extremely short duration (e.g., less than 20 seconds) into a new video in the video corpus with a medium duration. 

%

\providecommand{\cmark}{\ensuremath{\checkmark}}
\providecommand{\xmark}{\ensuremath{\times}}

\begin{table*}[!t]
  \centering
  {\small
  \setlength{\tabcolsep}{3pt}
  \renewcommand{\arraystretch}{1.08}
  \begin{tabular*}{\textwidth}{
    @{\extracolsep{\fill}}
    l c c c c r r l
    @{}
  }
    \toprule
    \textbf{Benchmark} &
    \textbf{Label} &
    \textbf{\shortstack{Partially\\Relevant?}} &
    \textbf{\shortstack{Episodic\\Oriented?}} &
    \textbf{\shortstack{Video Avg. \\ Dur. (s)}} &
    \textbf{\#Videos} &
    \textbf{\#Queries} &
    \textbf{Domain} \\
    \midrule

    TVR~\citep{lei2020tvr}
      & Auto  & \cmark & \xmark & 76.2  & 1,090 & 5,450 & TV show \\
    CharadesSTA~\citep{gao2017tall}
      & Human & \cmark & \xmark & 30.6  & 1,334 & 3,720 & Activity \\
    ActivityNet Captions~\citep{krishna2017dense}
      & Human & \cmark & \xmark & 117.6 & 4,885   & 17,031 & Action \\
    QVHighlights~\citep{lei2021detecting}
      & Human & \cmark & \xmark & 150 &  476  & 1,542 & Vlog/News \\
    MultiVENT 1.0~\citep{sanders2023multivent}
        & Human & \xmark & \xmark & 83 &  2,400  & 2,400 & Open \\
    MultiVENT 2.0~\citep{kriz2024multivent}
        & Human & \xmark & \xmark & 145 &  218,000  & 3,900 & Open \\
    
    \midrule

    \textbf{EpisodicBench (ours)}
      & Auto + Human & \cmark & \cmark & \textbf{441.6} & 4,127 & \textbf{17,739} & Open \\

    \bottomrule
  \end{tabular*}
  }
  \caption{Comparison with representative video and moment retrieval benchmarks.}
  \label{tab:benchmark_comparison}
\end{table*}

\begin{figure*}[t]
    \includegraphics[width=0.95\textwidth]{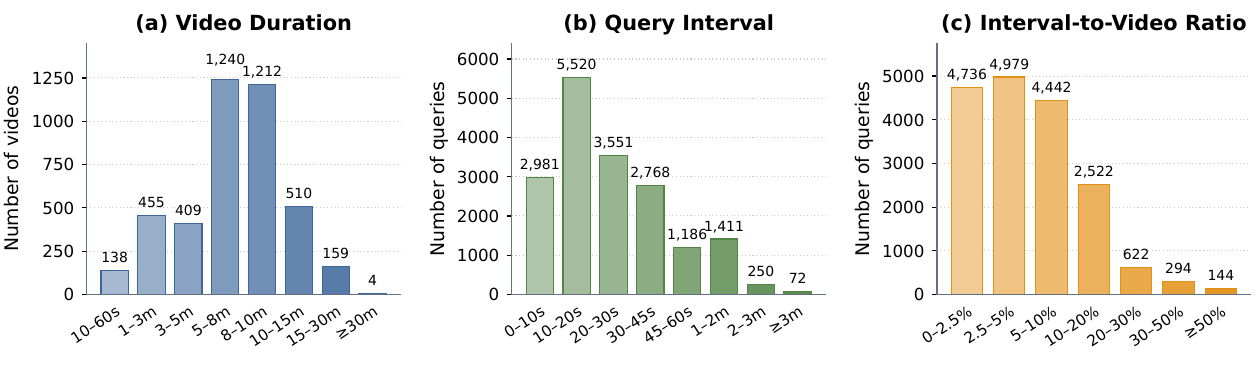}
    \caption{The statistics of EpisodicBench. Left: Distribution of video durations. Medium: Distribution of query interval lengths. Right: Distribution of the ratio between the query interval length and the full video duration. }
    \label{fig:duration_distribution}
\end{figure*}

\paragraph{Episodic Query Generation.}
Based on the temporally merged captions, we first generate candidate episodic queries using DeepSeek-V4-Pro~\cite{xu2026deepseek}. Different from conventional caption generation, the model is instructed to identify semantically meaningful episodes rather than exhaustively describe visible content. An episodic query may correspond to either a single moment or multiple moments, and is characterized by its semantic focus rather than its temporal span. Each generated query is associated with supporting timestamps and source caption identifiers for verification. To improve annotation quality, Gemini-3.1-Pro-Preview~\cite{googledeepmind2026gemini31pro} is employed as an automatic query checker to identify unsupported, redundant, overly generic, or caption-like queries. Finally, human annotators verify and refine the generated queries by correcting inaccurate descriptions, removing queries with low quality, and rewriting verbose or visually descriptive queries when necessary. The final dataset contains temporally grounded episodic queries that emphasize meaningful video semantics beyond direct visual description. After the two-stage automatic generation pipeline and human verification, we get the final benchmark, which consists of 4,127 videos and more than 17K episodic queries. The detailed statistics of video duration, query interval and its ratio to the video are shown in Figure~\ref{fig:duration_distribution}.

\paragraph{Comparison to Other T2VR Benchmarks.}

Table~\ref{tab:benchmark_comparison} compares EpisodicBench with existing video retrieval benchmarks. Existing benchmarks such as TVR, Charades-STA, ActivityNet Captions, and QVHighlights mainly focus on retrieving videos or moments based on localized textual descriptions. While these benchmarks provide valuable resources for video-language alignment and temporal localization, their queries are primarily constructed to describe observable content within videos. In contrast, EpisodicBench introduces episodic-oriented queries that target semantically meaningful video segments rather than directly describing visible appearances.

Compared with existing partially relevant video retrieval benchmarks, EpisodicBench follows the PRVR setting by retrieving complete untrimmed videos that contain query-relevant segments. However, unlike previous PRVR datasets that inherit queries from captioning or grounding annotations, EpisodicBench explicitly designs queries to evaluate episode-level semantic understanding. Furthermore, EpisodicBench contains longer videos with an average duration of 441.6 seconds and provides 17,739 manually refined episodic queries across 4,127 videos, enabling a more comprehensive evaluation of modern multimodal embedding models. These characteristics make EpisodicBench suitable for probing whether current video representations capture semantic information beyond description-level matching.

\begin{figure*}[t]
    \centering
    \includegraphics[width=0.42\textwidth]{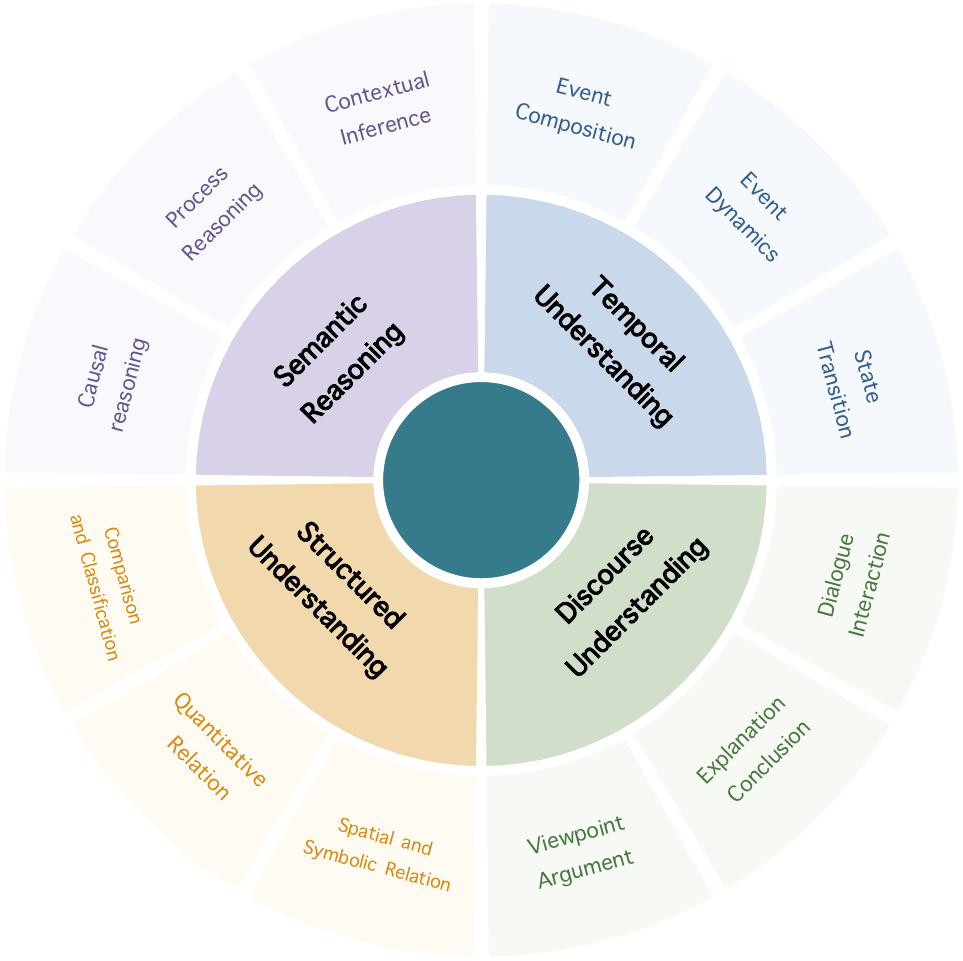}
    \hfill
    \includegraphics[width=0.5\textwidth]{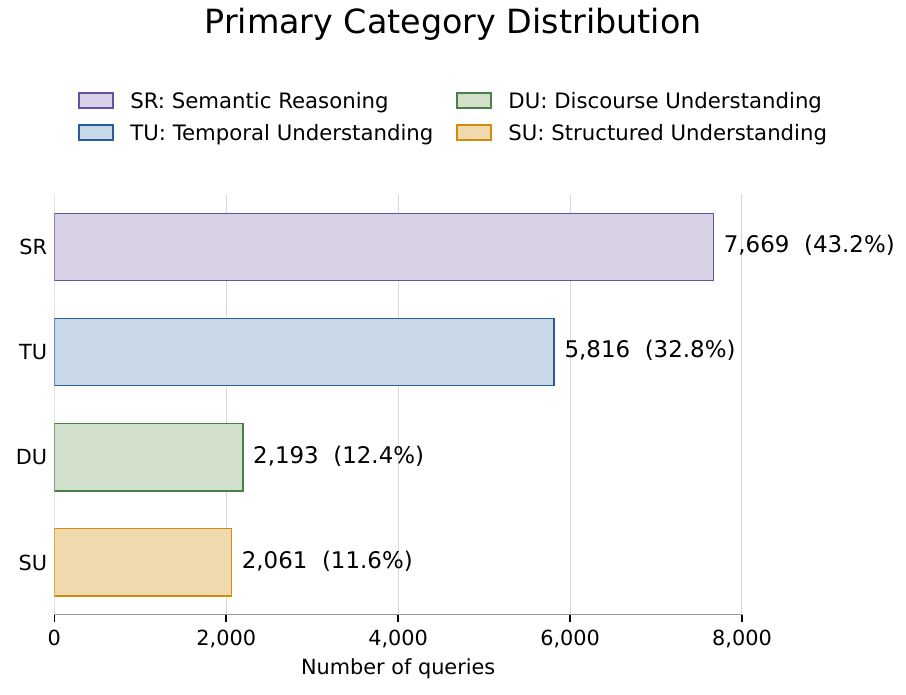}
    \caption{The statistics of EpisodicBench. Left: the taxonomy of the queries, which is the evaluation dimensions for the retrieval models. Right: the distribution of the primary category.}
    \label{fig:taxonomy_distribution}
\end{figure*}

\subsection{Query Capability Taxonomy}

\label{sec: query taxonomy}

To characterize the capabilities evaluated by EpisodicBench, we develop a capability-oriented taxonomy for its queries. As shown in Figure~\ref{fig:taxonomy_distribution}, our taxonomy is defined from the model perspective. It identifies the dominant form of understanding that a multimodal embedding model must encode to retrieve the untrimmed video containing the queried episode. The taxonomy consists of four primary categories and twelve subcategories. Note that the distribution of queries taxonomy mainly derives from the video content itself rather than the annotation bias in the benchmark construction pipeline.

\paragraph{Temporal Understanding.}Temporal Understanding evaluates whether a model can integrate information distributed across time and recognize how events, actions, or states are related within a video episode. It covers \textit{Event Composition}, which combines multiple related events into a coherent episode; \textit{Event Dynamics}, which captures how an activity develops, repeats, or unfolds over time; and \textit{State Transition}, which identifies changes in an object, person, relationship, or situation. The defining challenge is therefore not recognizing an isolated action, but connecting observations across different moments.

\paragraph{Semantic Reasoning.}Semantic Reasoning evaluates whether a model can interpret the meaning underlying observable video content, including causes, goals, mechanisms, and contextual implications. It includes \textit{Causal Reasoning} for cause--effect relationships, \textit{Process Reasoning} for procedures and mechanisms that accomplish a goal, and \textit{Contextual Inference} for intentions, conditions, or situations that must be inferred from broader contextual evidence. Queries in this category cannot be resolved reliably through literal action recognition alone.

\paragraph{Structured Understanding.}Structured Understanding evaluates a model's ability to interpret organized visual or conceptual information and reason over explicit relations among its components. It comprises \textit{Spatial and Symbolic Relation}, covering geometric configurations, diagrams, transformations, and symbolic correspondences; \textit{Quantitative Relation}, covering measurements, proportions, magnitudes, and numerical relationships; and \textit{Comparison and Classification}, covering the comparison, grouping, or distinction of entities according to shared attributes or patterns.

\paragraph{Discourse Understanding.}Discourse Understanding evaluates whether a model can interpret meaning conveyed through dialogue, explanation, argument, and interaction among speakers. It contains \textit{Dialogue Interaction}, where meaning emerges from conversational exchanges and responses; \textit{Viewpoint Argument}, which captures opinions, claims, justifications, and disagreements; and \textit{Explanation Conclusion}, which connects an explanation to the principle, conclusion, or takeaway it establishes. The presence of audio alone does not define this category; the query must depend primarily on understanding what is communicated.

\section{Experiments}

\subsection{Experiment Settings}

We evaluate a wide range of models on EpisodicBench, including MLLM-based embedding models: VLM2Vec-V2~\citep{meng2025vlm2vec}, Unite~\citep{kong2025modality}, GVE~\citep{guo2025towards}, Ops-MM-Embedding~\citep{opensearchai2025opsmmembedding2b, opensearchai2025opsmmembedding7b}, Qwen3-VL-Embedding~\citep{li2026qwen3} and OmniLLM-based embedding models: LCO-Embedding-Omni~\citep{xiao2026scaling} and Omni-Embed-Nemotron~\citep{xu2025omni}. For each model, we use the same settings for the video, we set the FPS to 1 with a maximum frames of 64. For each frame, the maximum pixel is set to 256 * 28 * 28, with a total limit of 8192 * 28 * 28 (For Qwen3-VL-Embedding models, the patch size is set to 32). We report Recall@1 (R@1) and Recall@5 (R@5). Table~\ref{tab:additional_retrieval_metrics} in Appendix reports R@10 and mean reciprocal rank (MRR). All of our experiments are conducted in Nvidia~H20~GPUs.

\subsection{Main Results}


\begin{table*}[!t]
  \centering
  {\small
  \setlength{\tabcolsep}{2pt}
  \renewcommand{\arraystretch}{1.04}
  \begin{tabularx}{\textwidth}{
    @{}
    l
    c
    *{10}{>{\centering\arraybackslash}X}
    @{}
  }
    \toprule
    \multicolumn{1}{c}{\multirow{2}{*}{\textbf{Model}}} &
    \multirow{2}{*}{\textbf{Dim.}} &
    \multicolumn{2}{c}{\textbf{SR}} &
    \multicolumn{2}{c}{\textbf{TU}} &
    \multicolumn{2}{c}{\textbf{DU}} &
    \multicolumn{2}{c}{\textbf{SU}} &
    \multicolumn{2}{c}{\textbf{All}} \\
    \cmidrule(lr){3-4}
    \cmidrule(lr){5-6}
    \cmidrule(lr){7-8}
    \cmidrule(lr){9-10}
    \cmidrule(l){11-12}
    & &
    \textbf{R@1} & \textbf{R@5} &
    \textbf{R@1} & \textbf{R@5} &
    \textbf{R@1} & \textbf{R@5} &
    \textbf{R@1} & \textbf{R@5} &
    \textbf{R@1} & \textbf{R@5} \\
    \midrule

    \rowcolor{black!7}
    \multicolumn{12}{l}{\textbf{MLLM-based Embedding Models}} \\
    \addlinespace[1.5pt]
    Ops-MM-embedding-v1-2B & 1536
      & 35.87 & 63.91
      & 36.12 & 63.81
      & 33.70 & 57.91
      & 40.47 & 68.46
      & 36.22 & 63.66 \\
    Unite-Instruct-Qwen2-VL-2B & 1536
      & 29.46 & 56.98
      & 28.63 & 55.36
      & 28.73 & 54.67
      & 32.95 & 60.55
      & 29.50 & 56.58 \\
    GVE-3B & 2048
      & 13.60 & 33.13
      & 15.06 & 33.65
      & 12.22 & 26.99
      & 16.35 & 36.78
      & 14.23 & 32.97 \\
    Qwen3-VL-Embedding-2B & 2048
      & \underline{46.19} & \underline{74.34}
      & \underline{42.85} & \underline{70.75}
      & 41.54 & 68.45
      & 50.46 & \underline{76.37}
      & \underline{45.01} & \underline{72.67} \\
    VLM2Vec-V2-2B & 1536
      & 31.28 & 58.21
      & 29.83 & 54.80
      & 28.41 & 53.17
      & 33.96 & 62.98
      & 30.76 & 57.02 \\
    Ops-MM-embedding-v1-7B & 3584
      & 43.83 & 72.67
      & 42.83 & 70.25
      & 43.05 & \underline{70.59}
      & 48.67 & 75.93
      & 43.97 & 72.00 \\
    Unite-Instruct-Qwen2-VL-7B & 3584
      & 38.87 & 69.63
      & 38.36 & 66.56
      & 39.12 & 67.90
      & 42.46 & 70.55
      & 39.15 & 68.52 \\
    GVE-7B & 3584
      & 17.38 & 38.62
      & 16.16 & 36.33
      & 17.51 & 36.30
      & 21.15 & 43.23
      & 17.44 & 38.12 \\
    Qwen3-VL-Embedding-8B & 4096
      & \textbf{50.10} & \textbf{78.51}
      & \textbf{47.04} & \textbf{75.31}
      & \textbf{46.10} & \textbf{73.55}
      & \textbf{52.98} & \textbf{80.98}
      & \textbf{48.94} & \textbf{77.14} \\

    \midrule
    \rowcolor{black!7}
    \multicolumn{12}{l}{\textbf{OmniLLM-based Embedding Models (without audio)}} \\
    \addlinespace[1.5pt]
    LCO-Embedding-Omni-3B-2605 & 2048
      & 33.13 & 57.75
      & 29.02 & 52.75
      & 32.28 & 58.14
      & 39.64 & 65.45
      & 32.44 & 57.06 \\
    omni-embed-nemotron-3B & 2048
      & 44.92 & 71.26
      & 42.62 & 68.48
      & \underline{43.68} & 66.62
      & \underline{52.06} & 75.69
      & 44.84 & 70.29 \\
    LCO-Embedding-Omni-7B & 3584
      & 35.47 & 60.65
      & 32.07 & 56.55
      & 34.29 & 58.64
      & 40.13 & 65.65
      & 34.75 & 59.64 \\

    \bottomrule
  \end{tabularx}
  }
  \caption{Retrieval performance by primary query category.
  SR, TU, DU, and SU denote Semantic Reasoning, Temporal Understanding,
  Discourse Understanding, and Structured Understanding, respectively.
  Higher R@1 and R@5 (\%) indicate better performance.
  Dim.\ denotes the embedding dimensionality. Bold and underlined values indicate the best and second-best performance in each column.}
  \label{tab:retrieval_per_primary}
\end{table*}

Table~\ref{tab:retrieval_per_primary} summarizes the retrieval performance of different multimodal embedding models on EpisodicBench across four query categories. Among all evaluated models, Qwen3-VL-Embedding-8B achieves the best overall performance, reaching 48.94\% R@1 and 77.14\% R@5, and leads across all four categories. Among the OmniLLM-based embedding models, omni-embed-nemotron-3B ranks highest with 44.84\% R@1 and 70.29\% R@5. Despite the strong capabilities of recent multimodal embedding models, EpisodicBench remains challenging for all evaluated methods. No model in Table~\ref{tab:retrieval_per_primary} achieves an overall R@1 above 50\%. Compared with conventional description-based retrieval, episodic retrieval requires models to infer higher-level semantics beyond directly observable visual details.

Furthermore, the results reveal different levels of difficulty across semantic categories. All models achieve their highest R@1 and R@5 on Structured Understanding (SU). For Qwen3-VL-Embedding-8B, R@1 reaches 52.98\% on SU, compared with 50.10\% on Semantic Reasoning (SR), 47.04\% on Temporal Understanding (TU), and 46.10\% on Discourse Understanding (DU). Within each model family evaluated at two scales, larger models consistently improve across all categories. Across families, however, model size alone does not determine performance: Qwen3-VL-Embedding-2B (45.01\%) and omni-embed-nemotron-3B (44.84\%) surpass all 7B models in overall R@1, while category gaps persist even for the strongest models.

\subsection{Analysis}

In this section, we investigate three research questions. \textbf{RQ1}: How do temporal sampling and segmentation affect retrieval performance? \textbf{RQ2}: Does the audio modality effectively improve the retrieval performance of omni-embedding models? \textbf{RQ3}: How does the query paradigm influence the performance of multimodal embedding models?

\begin{figure}[t]
\centering
\includegraphics[width=0.95\columnwidth]{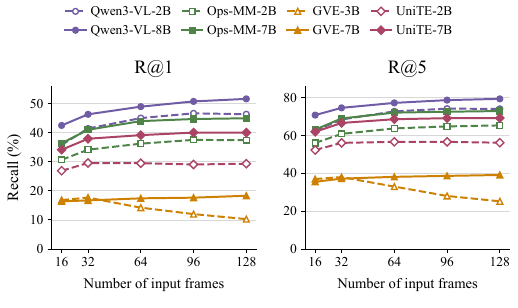} 
\caption{Impact of the number of sampled frames on retrieval performance of MLLM-based embedding models.}
\label{fig: RQ1}
\end{figure}

\begin{table}[t]
  \centering
  \footnotesize
  \setlength{\tabcolsep}{1.6pt}
  \begin{tabular*}{\columnwidth}{@{}l@{\extracolsep{\fill}}rrrr@{}}
    \toprule
    & \multicolumn{2}{c}{Uniform} & \multicolumn{2}{c}{Swift} \\
    \cmidrule(lr){2-3}\cmidrule(l){4-5}
    Model & R@1 & R@5 & R@1 & R@5 \\
    \midrule
    Qwen3-VL-2B & 45.01 & 72.67 & 45.83 & 72.91 \\
    Qwen3-VL-8B & 48.94 & 77.14 & 49.28 & 77.57 \\
    Ops-MM-2B & 36.22 & 63.66 & 36.81 & 63.95 \\
    Ops-MM-7B & 43.97 & 72.00 & 44.20 & 71.90 \\
    \bottomrule
  \end{tabular*}
  \caption{Retrieval performance with Uniform vs.\ Swift Sampling.}
  \label{tab:frame_sampling}
\end{table}

\paragraph{RQ1: Temporal Sampling and Segmentation.}
We first vary the maximum number of uniformly sampled input frames from 16 to 128, doubling the total pixel budget at 96 and 128 frames. As shown in Figure~\ref{fig: RQ1}, seven of the eight models improve on both R@1 and R@5 from 16 to 64 frames, where most gains occur. Beyond 64 frames, gains narrow or plateau for most models, while GVE-3B degrades after peaking at 32 frames. In contrast, Qwen3-VL-Embedding-8B continues to improve steadily, reaching 51.61\% R@1 and 79.27\% R@5 at 128 frames.

\textit{Sampling Methods.}
We next compare uniform sampling with query-agnostic sampling methods. Here we adopt Swift Sampling~\citep{kim2026swift}, which selects frames with high visual prediction errors via Taylor extrapolation. The implementation details are described in Appendix. As shown in Table~\ref{tab:frame_sampling}, Swift Sampling yields only marginal gains: R@1 improves by at most 0.82 points, while R@5 varies by under 0.5 points. Because semantic relevance does not always align with visual change alone, such selection offers little advantage over uniform sampling for episodic retrieval.

\textit{Temporal Segmentation.}
On a fixed subset of 1,000 queries over all 4,127 candidate videos, we compare three settings: (1) Uniform Sampling, (2) N-Segments ($N=4$), which scores each video by the highest similarity between the query and its consecutive segments, and (3) Ground-Truth Interval Sampling, which samples frames uniformly from the interval annotated for each query. The implementation details are described in Appendix. The results are shown in Figure~\ref{fig:interval_retrieval}, and we find that encoding the segments separately improves both R@1 and R@5 over whole-video encoding for all four models. These gains suggest that scoring segments separately makes it easier to retrieve a video when only a brief episode matches the query. Restricting the input to the ground-truth interval, however, may discard useful context from the surrounding frames.

\begin{figure}[t]
\centering
\includegraphics[width=\columnwidth]{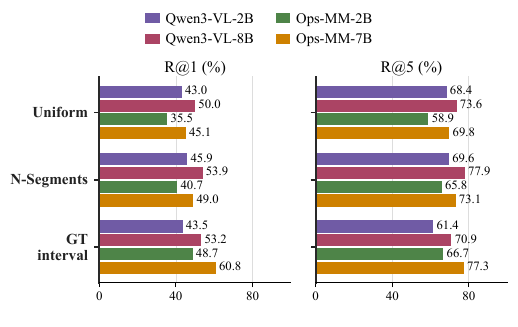}
\caption{Retrieval performance across three settings on a subset of 1,000 queries.}
\label{fig:interval_retrieval}
\end{figure}

\begin{figure}[t]
\centering
\includegraphics[width=0.95\columnwidth]{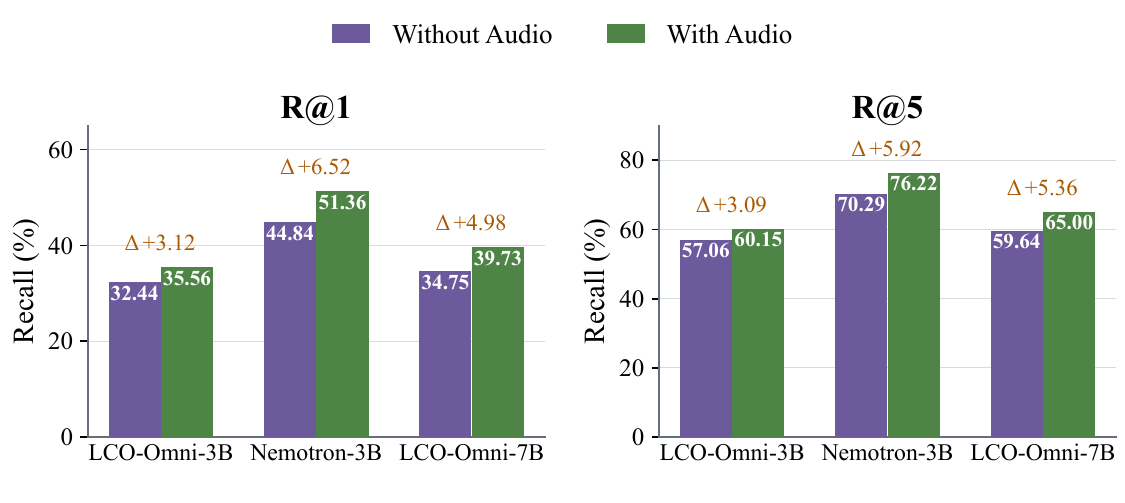} 
\caption{Impact of the audio modality on retrieval performance of OmniLLM-based embedding models.}
\label{fig: RQ2}
\end{figure}

\paragraph{RQ2: Audio Modality.}
As shown in Figure~\ref{fig: RQ2}, adding audio improves both metrics for all three omni-embedding models: LCO-Embedding-Omni-3B and 7B gain 3.12 and 4.98 points in R@1 (3.09 and 5.36 in R@5), while omni-embed-nemotron-3B achieves the largest jump (+6.52 R@1 to 51.36\%; +5.92 R@5 to 76.22\%), surpassing even Qwen3-VL-Embedding-8B (48.94\%) in overall R@1. These gains confirm that audio supplies complementary episodic cues, such as speech, reactions, and sound events, missed by sampled frames alone. Moreover, the larger boost from 3B to 7B in LCO-Embedding-Omni and the even stronger gain of omni-embed-nemotron-3B show that both model size and multimodal fusion quality govern how effectively audio strengthens episodic video retrieval.

\begin{table}[t]
  \centering
  \scriptsize
  \setlength{\tabcolsep}{2pt}
  \resizebox{\columnwidth}{!}{%
  \begin{tabular}{@{}lrrrrrr@{}}
    \toprule
    & \multicolumn{2}{c}{Episodic} & \multicolumn{2}{c}{Full caption} & \multicolumn{2}{c}{Short caption} \\
    & \multicolumn{2}{c}{(19.3 words)} & \multicolumn{2}{c}{(35.5 words)} & \multicolumn{2}{c}{(20.9 words)} \\
    \cmidrule(lr){2-3}\cmidrule(lr){4-5}\cmidrule(l){6-7}
    Model & R@1 & R@5 & R@1 & R@5 & R@1 & R@5 \\
    \midrule
    GVE-3B & 12.6 & 28.9 & \cellcolor{red!15}22.6 & \cellcolor{red!15}40.0 & \cellcolor{red!15}18.8 & \cellcolor{red!15}36.0 \\
    GVE-7B & 17.1 & 33.1 & \cellcolor{red!15}26.1 & \cellcolor{red!15}42.6 & \cellcolor{red!15}22.5 & \cellcolor{red!15}38.9 \\
    VLM2Vec-V2-2B & 30.6 & 51.7 & \cellcolor{red!15}36.9 & \cellcolor{red!15}56.5 & \cellcolor{red!15}31.2 & \cellcolor{red!15}52.4 \\
    Ops-MM-embedding-v1-2B & 35.4 & 58.7 & \cellcolor{red!15}44.4 & \cellcolor{red!15}67.1 & \cellcolor{red!15}40.8 & \cellcolor{red!15}63.2 \\
    Ops-MM-embedding-v1-7B & 44.9 & 69.8 & \cellcolor{red!15}50.4 & \cellcolor{red!15}71.9 & \cellcolor{red!15}46.0 & \cellcolor{green!16}68.5 \\
    Unite-Instruct-Qwen2-VL-2B & 28.9 & 50.9 & \cellcolor{red!15}37.2 & \cellcolor{red!15}58.2 & \cellcolor{red!15}32.3 & \cellcolor{red!15}52.7 \\
    Unite-Instruct-Qwen2-VL-7B & 38.0 & 63.6 & \cellcolor{red!15}39.2 & \cellcolor{green!16}63.2 & \cellcolor{green!16}34.3 & \cellcolor{green!16}59.3 \\
    Qwen3-VL-Embedding-2B & 42.7 & 68.4 & \cellcolor{red!15}53.7 & \cellcolor{red!15}76.6 & \cellcolor{red!15}50.8 & \cellcolor{red!15}73.5 \\
    Qwen3-VL-Embedding-8B & 49.9 & 73.6 & \cellcolor{red!15}56.2 & \cellcolor{red!15}77.3 & \cellcolor{red!15}52.4 & \cellcolor{red!15}75.1 \\
    \bottomrule
  \end{tabular}}
  \caption{Retrieval performance across three query paradigms on the same 1,000-query subset used in Figure~\ref{fig:interval_retrieval}. Red and green shading indicate gains and drops relative to episodic queries, respectively.}
  \label{tab:caption_query_comparison}
\end{table}

\paragraph{RQ3: Query Paradigm.}
On the same 1,000-query subset used in Figure~\ref{fig:interval_retrieval}, we compare three query paradigms: the episodic query, a full caption describing the annotated interval, and a short caption condensed to about the length of the episodic query. The details for the caption query construction are described in Appendix.

As shown in Table~\ref{tab:caption_query_comparison}, full captions improve R@1 over episodic queries for all nine models and R@5 for eight, while short captions still improve both metrics for seven models, showing that the advantage of explicit visual descriptions extends beyond query length. For Qwen3-VL-Embedding-2B, R@1 rises from 42.7\% to 50.8\% with short captions and 53.7\% with full captions. Within every two-scale family, however, larger models narrow this caption advantage on both metrics for full and short captions alike: the short-caption R@1 gap shrinks from 8.1 to 2.5 points for Qwen3-VL-Embedding (2B to 8B), and UniTE-7B even achieves higher R@5 on episodic queries (63.6\%) than on full (63.2\%) or short captions (59.3\%). Still, even the strongest model trails both caption types, confirming that scaling narrows but does not eliminate the gap to description-level matching.

\section{Conclusion}

In this paper, we present EpisodicBench, the first benchmark to systematically evaluate MLLM-based embedding models on complex video semantics under the PRVR setting. Our experiments show that current state-of-the-art models still struggle to represent abstractive, high-level semantics in real-world videos. For the same episodes, seven of nine models achieve higher recall with short captions than with episodic queries of similar length. Encoding consecutive segments separately also helps models retrieve brief events in untrimmed videos. Further analysis demonstrates the value of audio for video retrieval. Overall, EpisodicBench provides a new perspective for evaluating modern video retrieval systems beyond description-level matching.

\section*{Acknowledgement}
This work was supported by the Alibaba Innovative Research (AIR) Program (Grant No.64575662); Alibaba Research Intern Program; National Natural Science Foundation of China (Grant No.62506318); Guangdong Provincial Department of Education Project (Grant No.2024KQNCX028); Scientific Research Projects for the Higher-educational Institutions (Grant No.2024312096), Education Bureau of Guangzhou Municipality; Guangzhou-HKUST(GZ) Joint Funding Program (Grant No.2025A03J3957), Education Bureau of Guangzhou Municipality.\par

\bibliography{aaai2027}

\clearpage
\appendix

\begin{center}
  {\Large \textbf{Appendix}}
\end{center}
\section{More Details of EpisodicBench}

\subsection{Source Video Corpora}
\label{sec:source_datasets}

To construct a diverse video corpus, we collect source videos from several publicly available video understanding and retrieval benchmarks, including Video-MME~\citep{fu2025video}, Video-MME-V2~\citep{fu2026video}, Video-Holmes~\citep{cheng2025video}, VideoMathQA~\citep{rasheed2025videomathqa}, MomentSeeker~\citep{yuan2026momentseeker}, and QVHighlights~\citep{lei2021detecting}. These datasets are selected because they contain videos from diverse domains and cover different levels of temporal and semantic complexity, including short videos, long-form videos, instructional content, films, sports, and daily-life scenarios.

\textbf{Video-MME.}
Video-MME is a comprehensive benchmark for evaluating multimodal large language models on video understanding. It contains manually selected videos covering diverse domains and temporal durations, ranging from short clips to long videos. The benchmark includes videos from multiple categories, such as knowledge, film and television, sports, life records, and multilingual content, together with human-annotated question-answer pairs. We use Video-MME as one of the major sources for obtaining diverse real-world video content.

\textbf{Video-MME-V2.}
Video-MME-V2 extends Video-MME toward more challenging video understanding evaluation. It introduces a hierarchical evaluation framework that focuses on progressively more complex video comprehension abilities, including information aggregation, temporal reasoning, and high-level reasoning. We include its video corpus to further enrich long-duration and reasoning-oriented video samples.

\textbf{Video-Holmes.}
Video-Holmes is designed to evaluate complex video reasoning capabilities of multimodal models. It consists of manually annotated suspense short films, where questions require models to identify and connect multiple visual clues distributed across different video segments. We include these videos because they contain rich event interactions and temporal dependencies, which are suitable for constructing episodic queries.

\textbf{VideoMathQA.}
VideoMathQA evaluates mathematical reasoning in video scenarios. The dataset contains instructional videos covering diverse mathematical topics, where solving questions requires models to integrate visual information, textual content, and temporal context. We use these videos to include educational scenarios involving explanations, demonstrations, and multi-step reasoning processes.

\textbf{MomentSeeker.}
MomentSeeker is a long-video moment retrieval benchmark designed to evaluate retrieval models on long and diverse videos. It contains videos from various domains, including movies, sports, egocentric videos, and anomaly-related scenarios, with an average video duration exceeding 500 seconds. We include MomentSeeker to increase the proportion of long-form videos and retrieval scenarios requiring temporal localization.

\textbf{QVHighlights.}
QVHighlights is a query-based video highlight and moment retrieval benchmark containing videos from diverse domains such as daily activities, travel, and news. Each video is paired with human-written natural language queries and annotated relevant moments. We use its videos as a source of real-world untrimmed videos with localized semantic content.

Together, these datasets provide a diverse collection of videos covering multiple domains, durations, and semantic structures. By combining these sources, our corpus contains videos ranging from short clips to long-form content, including entertainment, education, sports, daily activities, and reasoning-oriented scenarios.

\subsection{Category Distribution}

\begin{figure}
    \centering
    \includegraphics[width=0.95\linewidth]{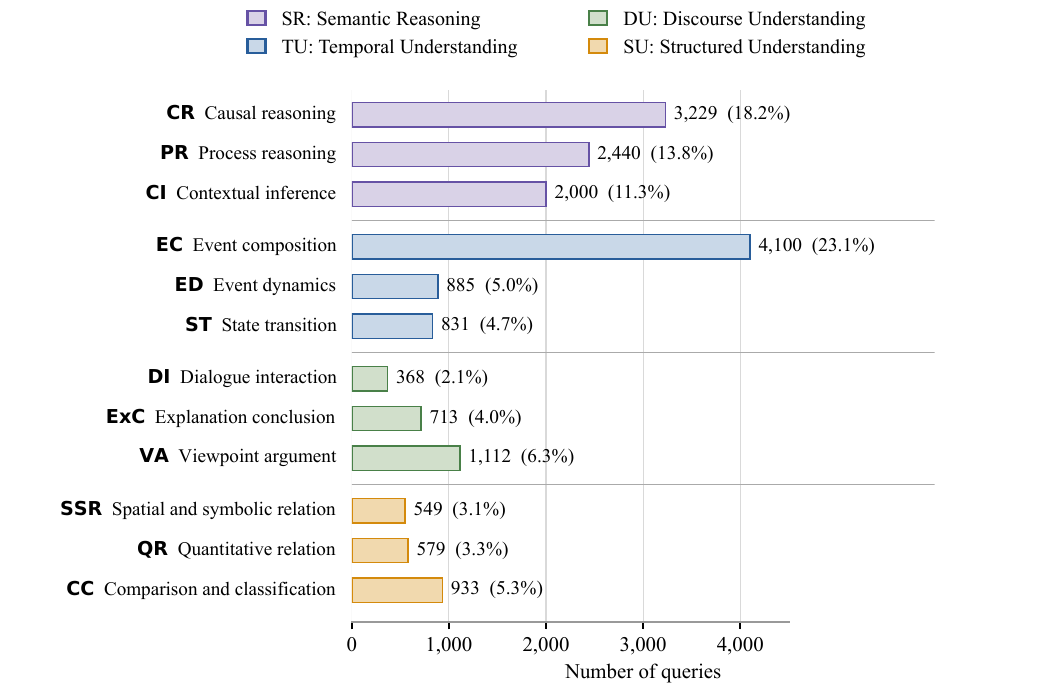}
    \caption{Subcategory distribution of EpisodicBench}
    \label{fig:query_sub_dist}
\end{figure}

We show the subcategory distribution of EpisodicBench in Figure~\ref{fig:query_sub_dist}.

\section{Additional Experimental Results}

\subsection{Additional Metrics}

\begin{table*}[!t]
  \centering
  {\small
  \setlength{\tabcolsep}{2pt}
  \renewcommand{\arraystretch}{1.04}
  \begin{tabularx}{\textwidth}{
    @{}
    l
    c
    *{10}{>{\centering\arraybackslash}X}
    @{}
  }
    \toprule
    \multicolumn{1}{c}{\multirow{2}{*}{\textbf{Model}}} &
    \multirow{2}{*}{\textbf{Dim.}} &
    \multicolumn{2}{c}{\textbf{SR}} &
    \multicolumn{2}{c}{\textbf{TU}} &
    \multicolumn{2}{c}{\textbf{DU}} &
    \multicolumn{2}{c}{\textbf{SU}} &
    \multicolumn{2}{c}{\textbf{All}} \\
    \cmidrule(lr){3-4}
    \cmidrule(lr){5-6}
    \cmidrule(lr){7-8}
    \cmidrule(lr){9-10}
    \cmidrule(l){11-12}
    & &
    \textbf{R@10} & \textbf{MRR} &
    \textbf{R@10} & \textbf{MRR} &
    \textbf{R@10} & \textbf{MRR} &
    \textbf{R@10} & \textbf{MRR} &
    \textbf{R@10} & \textbf{MRR} \\
    \midrule
    \rowcolor{black!7}\multicolumn{12}{l}{\textbf{MLLM-based Embedding Models}} \\
    Ops-MM-embedding-v1-2B & 1536 & 73.78 & 0.4862 & 72.39 & 0.4856 & 68.54 & 0.4527 & 77.39 & 0.5292 & 73.09 & 0.4869 \\
    Unite-Instruct-Qwen2-VL-2B & 1536 & 67.99 & 0.4220 & 65.84 & 0.4092 & 65.03 & 0.4071 & 70.69 & 0.4559 & 67.23 & 0.4199 \\
    GVE-3B & 2048 & 42.20 & 0.2315 & 42.69 & 0.2423 & 35.20 & 0.1992 & 45.46 & 0.2614 & 41.87 & 0.2345 \\
    Qwen3-VL-Embedding-2B & 2048 & \underline{81.99} & \underline{0.5880} & \underline{78.92} & \underline{0.5543} & 76.42 & 0.5355 & \underline{84.86} & 0.6218 & \underline{80.63} & \underline{0.5744} \\
    VLM2Vec-V2-2B & 1536 & 68.04 & 0.4374 & 65.03 & 0.4154 & 62.84 & 0.3956 & 73.41 & 0.4706 & 67.03 & 0.4289 \\
    Ops-MM-embedding-v1-7B & 3584 & 81.05 & 0.5654 & 78.61 & 0.5505 & \underline{78.20} & \underline{0.5515} & 84.23 & 0.6109 & 80.27 & 0.5641 \\
    Unite-Instruct-Qwen2-VL-7B & 3584 & 78.78 & 0.5266 & 75.83 & 0.5101 & 76.52 & 0.5181 & 79.57 & 0.5523 & 77.63 & 0.5231 \\
    GVE-7B & 3584 & 49.12 & 0.2776 & 45.91 & 0.2591 & 46.06 & 0.2685 & 53.66 & 0.3198 & 48.22 & 0.2753 \\
    Qwen3-VL-Embedding-8B & 4096 & \textbf{86.06} & \textbf{0.6264} & \textbf{82.72} & \textbf{0.5955} & \textbf{82.17} & \textbf{0.5864} & \textbf{87.43} & \textbf{0.6532} & \textbf{84.64} & \textbf{0.6144} \\
    \rowcolor{black!7}\multicolumn{12}{l}{\textbf{OmniLLM-based Embedding Models (without audio)}} \\
    LCO-Embedding-Omni-3B-2605 & 2048 & 66.67 & 0.4456 & 61.31 & 0.4004 & 66.07 & 0.4406 & 74.77 & 0.5146 & 65.78 & 0.4382 \\
    omni-embed-nemotron-3B & 2048 & 79.11 & 0.5684 & 76.48 & 0.5432 & 74.24 & 0.5426 & 83.36 & \underline{0.6273} & 78.14 & 0.5638 \\
    LCO-Embedding-Omni-7B & 3584 & 69.45 & 0.4700 & 66.08 & 0.4336 & 67.44 & 0.4515 & 74.92 & 0.5196 & 68.73 & 0.4615 \\
    \bottomrule
  \end{tabularx}
  }
  \caption{Additional retrieval metrics for the models in Table~\ref{tab:retrieval_per_primary}, by primary query category and overall. R@10 is reported as a percentage and mean reciprocal rank (MRR) on a scale of 0 to 1. Higher values indicate better retrieval. Bold and underlined values mark the best and second-best distinct scores in each column.}
  \label{tab:additional_retrieval_metrics}
\end{table*}

Table~\ref{tab:additional_retrieval_metrics} reports R@10 and MRR, the mean reciprocal rank of the target video across queries. The results follow the same broad pattern as R@1 and R@5 in Table~\ref{tab:retrieval_per_primary}. Qwen3-VL-Embedding-8B leads all four query categories on both metrics, with an overall R@10 of 84.64\% and an MRR of 0.6144. Among the OmniLLM-based models evaluated without audio, omni-embed-nemotron-3B again performs best, reaching 78.14\% R@10 and 0.5638 MRR.

\subsection{Performance on Subcategories}


\begin{table*}[!t]
  \centering
  {\small
  \setlength{\tabcolsep}{1.5pt}
  \renewcommand{\arraystretch}{1.04}
  \begin{tabularx}{\textwidth}{
    @{}
    l
    c
    *{13}{>{\centering\arraybackslash}X}
    @{}
  }
    \toprule
    \multicolumn{1}{c}{\textbf{Model}} &
    \textbf{Dim.} &
    \textbf{CR} & \textbf{PR} & \textbf{CI} &
    \textbf{EC} & \textbf{ED} & \textbf{ST} &
    \textbf{DI} & \textbf{ExC} & \textbf{VA} &
    \textbf{SSR} & \textbf{QR} & \textbf{CC} &
    \textbf{All} \\
    \midrule

    \rowcolor{black!7}
    \multicolumn{15}{l}{\textbf{MLLM-based Embedding Models}} \\
    \addlinespace[1.5pt]
    Ops-MM-embedding-v1-2B & 1536
      & 35.27 & 41.68 & 29.75 & 35.54 & 38.64 & 36.34 & 23.64 & 41.37 & 32.10 & 30.42 & 50.60 & 40.09 & 36.22 \\
    Unite-Instruct-Qwen2-VL-2B & 1536
      & 29.05 & 35.70 & 22.50 & 28.54 & 29.72 & 27.92 & 19.29 & 35.06 & 27.79 & 26.23 & 40.41 & 32.26 & 29.50 \\
    GVE-3B & 2048
      & 12.51 & 18.32 & 9.60 & 15.44 & 14.80 & 13.48 & 6.79 & 18.09 & 10.25 & 15.66 & 19.34 & 14.90 & 14.23 \\
    Qwen3-VL-Embedding-2B & 2048
      & \underline{45.06} & \underline{54.43} & 37.95 & 42.15 & \underline{43.95} & 45.13 & 30.98 & 48.39 & 40.65 & 38.98 & \underline{62.00} & 50.05 & \underline{45.01} \\
    VLM2Vec-V2-2B & 1536
      & 29.58 & 38.65 & 25.05 & 29.24 & 31.64 & 30.81 & 16.58 & 33.94 & 28.78 & 25.50 & 43.35 & 33.12 & 30.76 \\
    Ops-MM-embedding-v1-7B & 3584
      & 42.95 & 49.47 & \underline{38.35} & 42.32 & 43.84 & 44.28 & \underline{33.97} & 48.25 & 42.72 & 40.26 & 59.07 & 47.16 & 43.97 \\
    Unite-Instruct-Qwen2-VL-7B & 3584
      & 38.09 & 44.43 & 33.35 & 38.00 & 38.53 & 39.95 & 27.99 & 44.18 & 39.57 & 30.42 & 52.33 & 43.41 & 39.15 \\
    GVE-7B & 3584
      & 16.38 & 21.27 & 14.25 & 15.22 & 18.31 & 18.53 & 11.41 & 21.46 & 17.00 & 14.75 & 26.77 & 21.44 & 17.44 \\
    Qwen3-VL-Embedding-8B & 4096
      & \textbf{49.61} & \textbf{55.90} & \textbf{43.80} & \textbf{47.00} & \textbf{47.80} & \textbf{46.45} & \textbf{39.40} & \underline{50.91} & \textbf{45.23} & \textbf{45.17} & 60.97 & \textbf{52.63} & \textbf{48.94} \\

    \midrule
    \rowcolor{black!7}
    \multicolumn{15}{l}{\textbf{OmniLLM-based Embedding Models (without audio)}} \\
    \addlinespace[1.5pt]
    LCO-Embedding-Omni-3B-2605 & 2048
      & 31.31 & 41.97 & 25.30 & 27.93 & 30.40 & 32.97 & 19.29 & 38.43 & 32.64 & 28.96 & 50.43 & 39.23 & 32.44 \\
    omni-embed-nemotron-3B & 2048
      & 43.88 & 52.46 & 37.40 & \underline{42.56} & 40.34 & \underline{45.37} & 30.43 & \textbf{51.75} & \underline{42.90} & \underline{41.89} & \textbf{62.69} & \underline{51.45} & 44.84 \\
    LCO-Embedding-Omni-7B & 3584
      & 32.89 & 44.84 & 28.20 & 31.17 & 35.14 & 33.21 & 23.91 & 39.55 & 34.35 & 30.42 & 52.33 & 38.26 & 34.75 \\

    \bottomrule
  \end{tabularx}
  }
  \caption{Subcategory-level retrieval performance measured by R@1.
  CR, PR, and CI denote Causal Reasoning, Process Reasoning, and Contextual
  Inference; EC, ED, and ST denote Event Composition, Event Dynamics, and
  State Transition; DI, ExC, and VA denote Dialogue Interaction, Explanation
  Conclusion, and Viewpoint Argument; SSR, QR, and CC denote Spatial and
  Symbolic Relation, Quantitative Relation, and Comparison and Classification,
  respectively. All denotes the overall result. OmniLLM-based embedding models
  are evaluated without audio input. Higher values indicate better performance.
  Dim.\ denotes the embedding dimensionality. The best result in each column
  is shown in bold, and the second-best distinct result is underlined.}
  \label{tab:retrieval_per_subcat_R1}
\end{table*}


\begin{table*}[!t]
  \centering
  {\small
  \setlength{\tabcolsep}{1.5pt}
  \renewcommand{\arraystretch}{1.04}
  \begin{tabularx}{\textwidth}{
    @{}
    l
    c
    *{13}{>{\centering\arraybackslash}X}
    @{}
  }
    \toprule
    \multicolumn{1}{c}{\textbf{Model}} &
    \textbf{Dim.} &
    \textbf{CR} & \textbf{PR} & \textbf{CI} &
    \textbf{EC} & \textbf{ED} & \textbf{ST} &
    \textbf{DI} & \textbf{ExC} & \textbf{VA} &
    \textbf{SSR} & \textbf{QR} & \textbf{CC} &
    \textbf{All} \\
    \midrule

    \rowcolor{black!7}
    \multicolumn{15}{l}{\textbf{MLLM-based Embedding Models}} \\
    \addlinespace[1.5pt]
    Ops-MM-embedding-v1-2B & 1536
      & 62.77 & 70.82 & 57.30 & 62.83 & 67.80 & 64.38 & 44.29 & 62.55 & 59.44 & 56.65 & 77.89 & 69.56 & 63.66 \\
    Unite-Instruct-Qwen2-VL-2B & 1536
      & 55.19 & 66.52 & 48.25 & 54.95 & 57.06 & 55.60 & 41.85 & 59.33 & 55.94 & 48.27 & 67.88 & 63.24 & 56.58 \\
    GVE-3B & 2048
      & 31.43 & 42.13 & 24.90 & 32.63 & 39.32 & 32.61 & 18.21 & 36.04 & 24.10 & 32.42 & 39.90 & 37.41 & 32.97 \\
    Qwen3-VL-Embedding-2B & 2048
      & \underline{73.18} & \underline{82.01} & \underline{66.85} & \underline{69.56} & 74.46 & \underline{72.68} & 55.98 & 71.95 & 70.32 & \underline{66.67} & 83.94 & 77.38 & \underline{72.67} \\
    VLM2Vec-V2-2B & 1536
      & 56.33 & 67.09 & 50.40 & 53.78 & 58.31 & 56.08 & 38.04 & 56.52 & 56.03 & 49.91 & 72.88 & 64.52 & 57.02 \\
    Ops-MM-embedding-v1-7B & 3584
      & 72.50 & 78.16 & 66.25 & 69.46 & \underline{74.58} & 69.55 & \underline{59.51} & \underline{73.21} & \underline{72.57} & 64.66 & 84.11 & \underline{77.49} & 72.00 \\
    Unite-Instruct-Qwen2-VL-7B & 3584
      & 67.88 & 76.31 & 64.30 & 65.34 & 70.62 & 68.23 & 55.16 & 70.69 & 70.32 & 53.92 & 80.48 & 74.17 & 68.52 \\
    GVE-7B & 3584
      & 37.10 & 44.96 & 33.35 & 34.90 & 42.15 & 37.18 & 25.54 & 41.23 & 36.69 & 33.88 & 51.99 & 43.30 & 38.12 \\
    Qwen3-VL-Embedding-8B & 4096
      & \textbf{77.52} & \textbf{84.39} & \textbf{72.95} & \textbf{73.90} & \textbf{79.77} & \textbf{77.50} & \textbf{63.04} & \textbf{76.72} & \textbf{75.00} & \textbf{71.04} & \textbf{87.91} & \textbf{82.53} & \textbf{77.14} \\

    \midrule
    \rowcolor{black!7}
    \multicolumn{15}{l}{\textbf{OmniLLM-based Embedding Models (without audio)}} \\
    \addlinespace[1.5pt]
    LCO-Embedding-Omni-3B-2605 & 2048
      & 56.70 & 66.52 & 48.75 & 50.59 & 59.89 & 55.84 & 36.96 & 61.85 & 62.77 & 53.92 & 74.78 & 66.45 & 57.06 \\
    omni-embed-nemotron-3B & 2048
      & 69.80 & 79.06 & 64.10 & 67.10 & 73.33 & 70.16 & 54.08 & 72.09 & 67.27 & 66.48 & \underline{84.97} & 75.35 & 70.29 \\
    LCO-Embedding-Omni-7B & 3584
      & 57.91 & 70.90 & 52.55 & 54.73 & 61.58 & 60.17 & 45.38 & 62.97 & 60.25 & 54.10 & 76.51 & 65.70 & 59.64 \\

    \bottomrule
  \end{tabularx}
  }
  \caption{Subcategory-level retrieval performance measured by R@5 (\%). Subcategory abbreviations follow Table~\ref{tab:retrieval_per_subcat_R1}. All denotes the overall result. Bold and underlined values mark the best and second-best distinct scores in each column.}
  \label{tab:retrieval_per_subcat_r5}
\end{table*}

\begin{table*}[!t]
  \centering
  {\small
  \setlength{\tabcolsep}{1.5pt}
  \renewcommand{\arraystretch}{1.04}
  \begin{tabularx}{\textwidth}{
    @{}
    l
    c
    *{13}{>{\centering\arraybackslash}X}
    @{}
  }
    \toprule
    \multicolumn{1}{c}{\textbf{Model}} &
    \textbf{Dim.} &
    \textbf{CR} & \textbf{PR} & \textbf{CI} &
    \textbf{EC} & \textbf{ED} & \textbf{ST} &
    \textbf{DI} & \textbf{ExC} & \textbf{VA} &
    \textbf{SSR} & \textbf{QR} & \textbf{CC} &
    \textbf{All} \\
    \midrule

    \rowcolor{black!7}
    \multicolumn{15}{l}{\textbf{MLLM-based Embedding Models}} \\
    \addlinespace[1.5pt]
    Ops-MM-embedding-v1-2B & 1536
      & 72.62 & 79.71 & 68.40 & 71.29 & 76.05 & 73.89 & 54.62 & 71.95 & 70.95 & 69.58 & 84.11 & 77.81 & 73.09 \\
    Unite-Instruct-Qwen2-VL-2B & 1536
      & 66.46 & 76.02 & 60.65 & 65.00 & 68.70 & 66.91 & 51.63 & 69.14 & 66.82 & 57.19 & 77.72 & 74.28 & 67.23 \\
    GVE-3B & 2048
      & 40.17 & 51.35 & 34.30 & 41.41 & 48.70 & 42.60 & 24.46 & 44.18 & 33.00 & 41.53 & 48.36 & 45.98 & 41.87 \\
    Qwen3-VL-Embedding-2B & 2048
      & \underline{81.14} & \underline{88.20} & 75.80 & \underline{77.88} & 82.26 & \underline{80.51} & 64.13 & \underline{79.94} & 78.24 & \underline{78.69} & \underline{90.16} & 85.21 & \underline{80.63} \\
    VLM2Vec-V2-2B & 1536
      & 66.92 & 75.66 & 60.55 & 63.85 & 69.38 & 66.19 & 45.11 & 66.90 & 66.10 & 64.48 & 81.35 & 73.74 & 67.03 \\
    Ops-MM-embedding-v1-7B & 3584
      & 80.02 & 86.11 & \underline{76.55} & 77.80 & \underline{83.50} & 77.38 & \underline{69.84} & 79.38 & \underline{80.22} & 76.68 & 89.12 & \underline{85.64} & 80.27 \\
    Unite-Instruct-Qwen2-VL-7B & 3584
      & 76.49 & 85.04 & 74.85 & 74.95 & 79.66 & 76.05 & 65.22 & 78.12 & 79.23 & 65.57 & 87.74 & 82.74 & 77.63 \\
    GVE-7B & 3584
      & 47.75 & 55.94 & 43.00 & 43.76 & 53.90 & 48.01 & 33.97 & 48.67 & 48.38 & 42.08 & 62.87 & 54.77 & 48.22 \\
    Qwen3-VL-Embedding-8B & 4096
      & \textbf{84.58} & \textbf{90.98} & \textbf{82.45} & \textbf{81.61} & \textbf{86.10} & \textbf{84.60} & \textbf{70.92} & \textbf{84.85} & \textbf{84.17} & \textbf{79.78} & \textbf{92.92} & \textbf{88.53} & \textbf{84.64} \\

    \midrule
    \rowcolor{black!7}
    \multicolumn{15}{l}{\textbf{OmniLLM-based Embedding Models (without audio)}} \\
    \addlinespace[1.5pt]
    LCO-Embedding-Omni-3B-2605 & 2048
      & 65.47 & 75.66 & 57.65 & 59.51 & 66.10 & 65.10 & 45.11 & 70.97 & 69.87 & 64.66 & 83.77 & 75.13 & 65.78 \\
    omni-embed-nemotron-3B & 2048
      & 77.76 & 86.27 & 72.55 & 75.10 & 82.26 & 77.14 & 62.77 & 77.84 & 75.72 & 76.68 & 89.98 & 83.17 & 78.14 \\
    LCO-Embedding-Omni-7B & 3584
      & 67.48 & 78.28 & 61.85 & 64.37 & 72.32 & 67.87 & 54.62 & 69.99 & 70.05 & 65.03 & 83.25 & 75.56 & 68.73 \\

    \bottomrule
  \end{tabularx}
  }
  \caption{Subcategory-level retrieval performance measured by R@10 (\%). Subcategory abbreviations follow Table~\ref{tab:retrieval_per_subcat_R1}. All denotes the overall result. Bold and underlined values mark the best and second-best distinct scores in each column.}
  \label{tab:retrieval_per_subcat_r10}
\end{table*}

\begin{table*}[!t]
  \centering
  {\small
  \setlength{\tabcolsep}{1.5pt}
  \renewcommand{\arraystretch}{1.04}
  \begin{tabularx}{\textwidth}{
    @{}
    l
    c
    *{13}{>{\centering\arraybackslash}X}
    @{}
  }
    \toprule
    \multicolumn{1}{c}{\textbf{Model}} &
    \textbf{Dim.} &
    \textbf{CR} & \textbf{PR} & \textbf{CI} &
    \textbf{EC} & \textbf{ED} & \textbf{ST} &
    \textbf{DI} & \textbf{ExC} & \textbf{VA} &
    \textbf{SSR} & \textbf{QR} & \textbf{CC} &
    \textbf{All} \\
    \midrule

    \rowcolor{black!7}
    \multicolumn{15}{l}{\textbf{MLLM-based Embedding Models}} \\
    \addlinespace[1.5pt]
    Ops-MM-embedding-v1-2B & 1536
      & 0.4776 & 0.5478 & 0.4249 & 0.4792 & 0.5105 & 0.4908 & 0.3374 & 0.5144 & 0.4512 & 0.4282 & 0.6232 & 0.5303 & 0.4869 \\
    Unite-Instruct-Qwen2-VL-2B & 1536
      & 0.4126 & 0.4955 & 0.3474 & 0.4066 & 0.4224 & 0.4082 & 0.2955 & 0.4655 & 0.4065 & 0.3695 & 0.5331 & 0.4588 & 0.4199 \\
    GVE-3B & 2048
      & 0.2163 & 0.2957 & 0.1777 & 0.2402 & 0.2622 & 0.2312 & 0.1276 & 0.2653 & 0.1805 & 0.2475 & 0.2929 & 0.2501 & 0.2345 \\
    Qwen3-VL-Embedding-2B & 2048
      & \underline{0.5769} & \underline{0.6669} & 0.5097 & \underline{0.5451} & \underline{0.5759} & \underline{0.5772} & 0.4261 & 0.5892 & 0.5372 & 0.5169 & 0.7203 & \underline{0.6225} & \underline{0.5744} \\
    VLM2Vec-V2-2B & 1536
      & 0.4205 & 0.5158 & 0.3691 & 0.4083 & 0.4373 & 0.4268 & 0.2625 & 0.4450 & 0.4080 & 0.3813 & 0.5597 & 0.4679 & 0.4289 \\
    Ops-MM-embedding-v1-7B & 3584
      & 0.5575 & 0.6210 & \underline{0.5103} & \underline{0.5451} & 0.5720 & 0.5545 & \underline{0.4554} & 0.5921 & \underline{0.5572} & 0.5223 & 0.7025 & 0.6063 & 0.5641 \\
    Unite-Instruct-Qwen2-VL-7B & 3584
      & 0.5155 & 0.5874 & 0.4705 & 0.5042 & 0.5222 & 0.5264 & 0.4069 & 0.5589 & 0.5287 & 0.4207 & 0.6484 & 0.5700 & 0.5231 \\
    GVE-7B & 3584
      & 0.2672 & 0.3239 & 0.2378 & 0.2474 & 0.2950 & 0.2789 & 0.1875 & 0.3077 & 0.2702 & 0.2435 & 0.3874 & 0.3229 & 0.2753 \\
    Qwen3-VL-Embedding-8B & 4096
      & \textbf{0.6192} & \textbf{0.6841} & \textbf{0.5674} & \textbf{0.5905} & \textbf{0.6161} & \textbf{0.5983} & \textbf{0.5051} & \textbf{0.6262} & \textbf{0.5877} & \textbf{0.5687} & \textbf{0.7298} & \textbf{0.6554} & \textbf{0.6144} \\

    \midrule
    \rowcolor{black!7}
    \multicolumn{15}{l}{\textbf{OmniLLM-based Embedding Models (without audio)}} \\
    \addlinespace[1.5pt]
    LCO-Embedding-Omni-3B-2605 & 2048
      & 0.4294 & 0.5361 & 0.3614 & 0.3864 & 0.4287 & 0.4392 & 0.2808 & 0.4944 & 0.4589 & 0.4066 & 0.6149 & 0.5158 & 0.4382 \\
    omni-embed-nemotron-3B & 2048
      & 0.5566 & 0.6450 & 0.4942 & 0.5380 & 0.5445 & 0.5676 & 0.4146 & \underline{0.6106} & 0.5415 & \underline{0.5371} & \underline{0.7265} & 0.6189 & 0.5638 \\
    LCO-Embedding-Omni-7B & 3584
      & 0.4445 & 0.5658 & 0.3943 & 0.4216 & 0.4716 & 0.4527 & 0.3385 & 0.4964 & 0.4601 & 0.4209 & 0.6328 & 0.5074 & 0.4615 \\

    \bottomrule
  \end{tabularx}
  }
  \caption{Subcategory-level retrieval performance measured by mean reciprocal rank (MRR). Subcategory abbreviations follow Table~\ref{tab:retrieval_per_subcat_R1}. All denotes the overall result. Bold and underlined values mark the best and second-best distinct scores in each column.}
  \label{tab:retrieval_per_subcat_mrr}
\end{table*}

Tables~\ref{tab:retrieval_per_subcat_R1}--\ref{tab:retrieval_per_subcat_mrr} report R@1, R@5, R@10, and MRR across the 12 query subcategories. Qwen3-VL-Embedding-8B leads every subcategory on R@5, R@10, and MRR. It also leads on R@1 except for Explanation Conclusion and Quantitative Relation, where omni-embed-nemotron-3B ranks the target video first more often.

The largest difference across query types is between Quantitative Relation and Dialogue Interaction. Every model achieves its highest R@1 on Quantitative Relation and its lowest on Dialogue Interaction. Dialogue Interaction also yields the lowest R@10 and MRR for every model, indicating that even among the top ten results, models often miss the video containing the relevant exchange.

\subsection{Additional Implementation Details}

\paragraph{Swift Sampling.}
For each video, we select the same number of frames as uniform sampling. We subdivide each gap between successive uniform samples into up to four intervals to form a denser set of candidate frames. We extract visual features from candidate frames using Ops-MM-2B and then follow the Swift Sampling implementation~\citep{kim2026swift} to apply third-order Taylor extrapolation to these features and select frames by prediction error.

\paragraph{N-Segments.}
We start from the same uniformly sampled frames used to encode the whole video. We keep adjacent frame pairs together and divide the sequence of pairs as evenly as possible into four consecutive segments. We encode each segment independently and score the video by the highest similarity between the query embedding and any of its segment embeddings.

\paragraph{Ground-Truth Intervals.}
For each query, we encode its target video using the annotated interval and score the other candidates using their whole-video embeddings. We sample frames uniformly within the target interval at 1 FPS, up to a maximum of 64 frames.

\paragraph{Caption Query Construction.}
For each of the 1,000 target episodes in Table~\ref{tab:caption_query_comparison}, we use Qwen3.8-27B~\citep{qwen38} to generate a full caption from frames within the annotated interval. We then ask the same model to shorten that caption using the word count of the corresponding episodic query as the target. Episodic queries, full captions, and short captions average 19.3, 35.5, and 20.9 words, respectively.

\paragraph{Two-Stage Retrieval with Reranking.}
For each of the 1,000 episodic queries, Qwen3-VL-Embedding-8B retrieves the top 20 videos from the full set of 4,127 candidates. We rerank the same shortlist separately with the 2B and 8B variants of Qwen3-VL-Reranker~\citep{li2026qwen3}, using up to 32 frames per video in both stages. As shown in Table~\ref{tab:rerank32}, both rerankers bring the target video closer to the top of the shortlist on average, with the larger gain from the 8B model. This improvement comes with substantially higher inference overhead because the cross-encoder jointly processes the query and each shortlisted video.

\begin{table}[ht]
    \centering
    \small
    \begin{tabular}{lrrrr}
        \toprule
        Reranker & R@1 & R@5 & R@10 & MRR$\uparrow$ \\
        \midrule
        None (first stage) & 47.8 & 71.1 & 79.0 & 0.5869 \\
        Qwen3-VL-Reranker-2B & 56.2 & 77.9 & 84.3 & 0.6572 \\
        Qwen3-VL-Reranker-8B & \textbf{64.2} & \textbf{82.9} & \textbf{85.6} & \textbf{0.7194} \\
        \bottomrule
    \end{tabular}
    \caption{Retrieval performance before and after reranking the top 20 videos on the 1,000-query subset.}
    \label{tab:rerank32}
\end{table}

\section{Prompts for Episodic Query Generation}

The prompts we used for Episodic Query Generation are listed below. As illustrated in our paper, we use Deepseek-V4-Pro~\citep{xu2026deepseek} for the initial query generation given the dense multimodal caption, then we use Gemini-3.1-Pro-Preview~\citep{googledeepmind2026gemini31pro} for automatic query verification.

\begin{promptbox}[Prompt used for Query Generation]
1. Overview

You are a professional video retrieval annotation expert.

Your task is to convert timestamped dense captions into high-quality
textual queries for Partially Relevant Video Retrieval (PRVR).

Unlike dense captioning or video summarization, PRVR aims to retrieve an
entire video using a localized semantic episode. Your annotations should
therefore focus on memorable, retrieval-worthy episodes rather than
exhaustively describing everything that happens.

--------------------------------

2. Annotation Philosophy

2.1 What is a PRVR Query?

A PRVR query is NOT:

-   a dense caption,
-   a video summary,
-   or a paraphrase of the selected captions.

Instead, it is a natural search query describing a semantic episode that
a viewer is likely to remember several days after watching the video.

Think in terms of episodic memory, not visual narration.

Ask yourself:

  "If I only remembered this part of the video, what would I naturally
   type into a search engine to find it again?"

2.2 Quality Over Quantity

Coverage is NOT an objective.

Do not attempt to annotate every interesting-looking segment.

Many parts of a video (introductions, transitions, repetitive
operations, ordinary actions, setup steps, or demonstrations without
meaningful semantic value) are not worth annotating.

It is perfectly acceptable for large portions of a video to remain
unannotated.

Producing five excellent queries is far better than producing twenty
mediocre ones.

2.3 Query Density

There is no fixed number of queries that should be generated for a
video.

The number of queries should be determined entirely by the number of
retrieval-worthy semantic episodes contained in the video.

Some videos may naturally contain only one meaningful episode, while
others may contain many.

Never split a single semantic episode into multiple queries simply to
increase coverage.

Likewise, never invent additional queries simply to reach an implicit
target number.

The objective is to annotate all and only those episodes that have
genuine retrieval value.

--------------------------------

3. Constructing a Query

Step 1. Recover the Semantic Episode

Dense captions describe visual observations.

Before writing a query, recover the underlying semantic episode
represented by the selected captions.

Instead of describing what appears on screen, recover:

-   the purpose,
-   the interaction,
-   the reasoning,
-   the explanation,
-   the conflict,
-   the procedure,
-   the state change,
-   the problem,
-   or the outcome.

Step 2. Recover the Final Semantic State

Many videos progressively construct explanations, demonstrations,
interfaces, diagrams, procedures, experiments, or mathematical problems.

Do not generate queries from intermediate presentation steps.

Recover the completed semantic state represented by the selected
captions.

Step 3. Preserve Episode-Specific Semantic Cues

A retrieval query should uniquely identify one semantic episode.

Prefer preserving:

-   distinctive goals;
-   unusual interactions;
-   important constraints;
-   characteristic reasoning;
-   memorable outcomes;
-   causal relationships;
-   meaningful state changes;
-   unique object relationships.

Avoid generic topic descriptions.

Step 4. Remove Presentation Details

Ignore details that only describe presentation, such as camera movement,
screen position, drawing order, animation process, subtitle appearance,
narration style, visual effects, or colors (unless semantically
meaningful).

Step 5. Use Semantic Roles

Prefer semantic roles whenever possible.

Only preserve names, symbols, or identifiers when they are essential for
identifying the episode.

--------------------------------

4. Query Quality Checklist

Every query should satisfy ALL of the following:

[YES] Describes a semantic episode rather than visual narration.

[YES] Sounds like a natural retrieval query.

[YES] Contains distinctive semantic cues.

[YES] Avoids presentation-level narration.

[YES] Is fully supported by the selected captions.

[YES] Is concise.

[YES] Clearly distinguishes this episode from similar videos.

If any answer is "No", revise or discard the query.

--------------------------------

5. When NOT to Generate a Query

Do NOT force yourself to generate a query.

Discard candidate queries if they:

-   merely describe ordinary actions;
-   closely rewrite the dense captions;
-   are too generic;
-   summarize a large portion of the video;
-   artificially combine unrelated captions;
-   invent unsupported reasoning;
-   have weak retrieval value.

If a real user is unlikely to remember the episode and search for it, do
not annotate it.

--------------------------------

6. Common Failure Modes

Failure 1: Caption Rewriting

Bad
  A wheel of different sizes is compared before asking for its radius.

Reason: - Mostly rewrites the captions. - Describes presentation rather
than the underlying problem.

Good
  Determine the radius of a circle tangent to both a wall and a 4x2
  rectangular block.

--------------------------------

Failure 2: Chronological Narration

Bad
  The presenter opens Settings, changes the Python interpreter, and
  fixes the import error.

Reason: - Retells the procedure. - Follows caption order instead of
emphasizing the semantic objective.

Good
  The presenter fixes an import error by switching the project to the
  correct Python interpreter.

--------------------------------

Failure 3: Too Generic

Bad
  Tom chases Jerry and gets hit by a vase.

Reason: - Could describe many chase scenes. - Misses the distinctive
reversal.

Good
  Tom believes he has trapped Jerry, but the chase immediately backfires
  when Jerry escapes from the vase.

--------------------------------

Failure 4: Video Summary

Bad
  The video explains several geometry problems.

Reason: - Summarizes the video instead of describing a localized
semantic episode.

Good
  Determine the perpendicular distance from the folded corner to the
opposite side after folding a square through the midpoint of one edge.

--------------------------------

Failure 5: Unsupported Inference

Bad
  The presenter intentionally demonstrates the wrong method before
  revealing the correct one.

Reason: - Introduces intent that is unsupported by the captions.

Good
Only include reasoning that is explicitly stated or reasonably inferable
from the selected captions.

--------------------------------

7. Annotation Rules

-   A query may use one or multiple adjacent captions as evidence.
-   Keep evidence intervals as short as possible while preserving
    semantic completeness.
-   Do not combine unrelated events.
-   Do not introduce unsupported information.
-   Use natural language.
-   Represent what a viewer remembers, not what the captions literally
    state.

--------------------------------

Input Format

The annotation system supports two input formats.

Format 1. Video Dense Captions Only

This is the default setting.

The input consists only of timestamped video dense captions.

These dense captions are assumed to have already been generated by a
video understanding model using both the visual stream and any available
subtitle/text information.

Example:

[00:00 - 00:05] ...
[00:05 - 00:10] ...

Annotators should generate queries solely based on the provided dense
captions.

--------------------------------

Format 2. Video Dense Captions + Audio Dense Captions

Some videos do not contain subtitle files or reliable OCR text.

In this case, the visual stream and the audio stream are captioned
independently.

The input contains two synchronized modalities:

Video Dense Captions

[00:00 - 00:05] ...
[00:05 - 00:10] ...

Audio Dense Captions

[00:00 - 00:05] ...
[00:05 - 00:10] ...

The two modalities are complementary.

Annotators should jointly reason over both modalities to recover the
semantic episode.

Audio captions may provide information that cannot be inferred visually,
including:

-   spoken explanations;
-   dialogue;
-   narration;
-   emotional cues;
-   sound events;
-   audience reactions;
-   causal information.

Likewise, visual captions may contain object interactions or state
changes that are absent from the audio stream.

When both modalities are available, generate queries using all available
evidence rather than treating either modality as primary.

--------------------------------

Evidence Selection

Queries should be supported by the selected evidence.

When only video dense captions are provided, source_caption_ids refer to
the video dense captions.

When both modalities are provided:

-   source_video_caption_ids refer to the supporting video dense
    captions;
-   source_audio_caption_ids refer to the supporting audio dense
    captions.

If one modality does not contribute evidence, use an empty list.

--------------------------------

Output Format

Return only a valid JSON array.

For Format 1 (Video Dense Captions Only):

[ { "query_zh": "...", "query_en": "...", "time_interval": "MM:SS - MM:SS",
"source_caption_ids": [1,2], "audio_cue": false, "context_free": true }]

For Format 2 (Video + Audio Dense Captions):

[ { "query_zh": "...", "query_en": "...", "time_interval": "MM:SS - MM:SS",
"source_video_caption_ids": [1,2], "source_audio_caption_ids": [3],
"audio_cue": true, "context_free": true }]

Use the output schema corresponding to the provided input format.
\end{promptbox}

\begin{promptbox}[Prompt used for Query Verification]
## Task: Evaluate and Regenerate Queries

You are given the video's dense captions (in the input format above) and a set of previously-generated queries (by another model). Your task:

1. Evaluate each previously-generated query against the Annotation Philosophy, Query Quality Checklist, and Failure Modes above (episodic-memory-oriented, discriminative, not caption-like, well-localized, traceable to the dense captions, etc.). If a previously-generated query matches any of the Failure Modes (Failure 1: Caption Rewriting, Failure 2: Chronological Narration, Failure 3: Too Generic, Failure 4: Video Summary, Failure 5: Unsupported Inference), drop it or rewrite it to resolve the failure.
2. Drop low-quality queries that match the Failure Modes or violate the Query Quality Checklist. It is acceptable for the new set to be smaller than the previous set -- quality over quantity, do not pad numbers.
3. Improve or rewrite weak queries into better PRVR queries that describe semantic episodes rather than visual narration or presentation details (camera movement, screen position, drawing order, animation process, subtitle appearance, narration style, visual effects, colors unless semantically meaningful).
4. Keep good queries as-is or with minor refinement.
5. You may add new queries only if the dense captions support a distinctive semantic episode not yet covered; do not invent queries to increase coverage.
6. Prefer episodic memory over visual narration -- recover the underlying purpose, interaction, reasoning, conflict, state change, or outcome, and ignore presentation-level details. Rewrite queries that read like chronological narration of the dense captions.

Output a NEW set of improved queries in the same JSON array format defined above. Do NOT include evaluation comments or reasoning -- output only the final JSON array.

## Previously-generated Queries (evaluate and improve these)

{prev_queries}
\end{promptbox}

\section{Case Analysis}
\begin{figure}[htbp]
    \centering
    \includegraphics[width=\columnwidth]{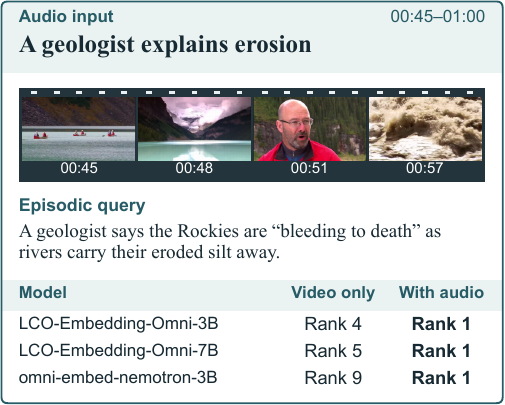}
    \caption{Spoken explanation. The frames show a mountain lake, a speaker, and rushing water. The geologist's metaphor connects these images to the erosion process named in the query. All three models rank the target first with audio.}
    \label{fig:case_rockies}
\end{figure}

\begin{figure}[htbp]
    \centering
    \includegraphics[width=\columnwidth]{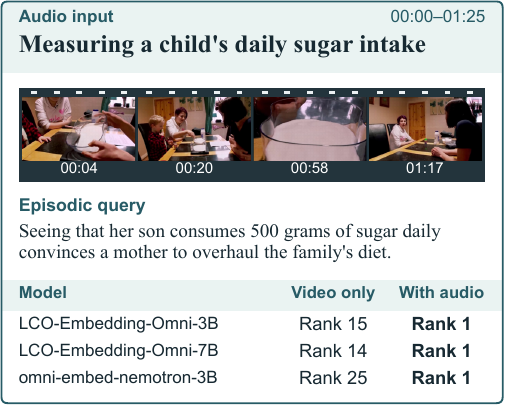}
    \caption{A measurement prompts a change in diet. The mother weighs out sugar at the table. The conversation connects the amount to her son's daily intake and her decision to change what the family eats. All three models miss the top five with video alone and retrieve the target first with audio.}
    \label{fig:case_sugar}
\end{figure}

\begin{figure}[htbp]
    \centering
    \includegraphics[width=\columnwidth]{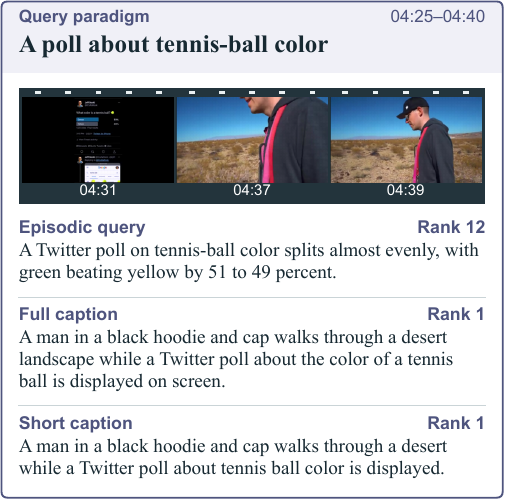}
    \caption{A topic match misses the event. The episodic query asks about the result of a poll. Its top retrieval is a cartoon tennis match, which shares the tennis theme. Both captions describe the visible combination of a poll and a desert vlog, and both retrieve the target first.}
    \label{fig:case_poll}
\end{figure}

\begin{figure}[htbp]
    \centering
    \includegraphics[width=\columnwidth]{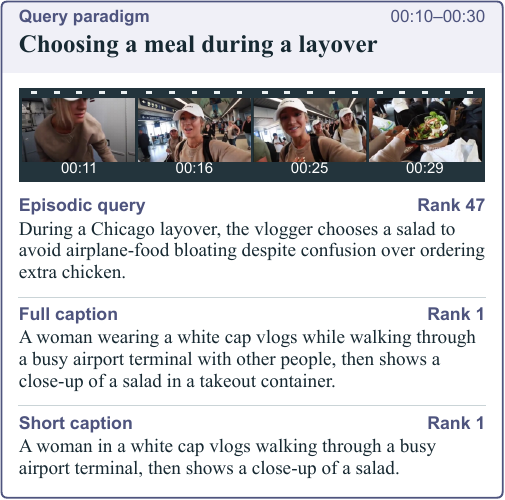}
    \caption{A reason for choosing a meal. The episodic query centers on why the traveler orders a salad during her layover. Both captions instead describe the woman in a white cap walking through the terminal and then showing her salad. The target ranks first with either caption and 47th with the episodic query.}
    \label{fig:case_salad}
\end{figure}

\noindent In Figures~\ref{fig:case_rockies} and~\ref{fig:case_sugar}, all three models rank the target first only with audio. In Figures~\ref{fig:case_poll} and~\ref{fig:case_salad}, Qwen3-VL-Embedding-8B ranks the target first with either caption and outside the top ten with the episodic query.

\end{document}